# HiLo-CBCT-LTR Dataset: A Comprehensive High- and Low-Dose Cone-Beam CT Phantom Dataset for Learned Tomographic Reconstruction

**Sepideh Hatamikia[1,2,3*], S M Ragib Shahriar Islam[3,2], Poorya MohammadiNasab[2,1], Ander Biguri[4], Paul Apfaltrer[5], Bernd Kremnitzer[5], Andrea Lorenz[3], Ilaria Cedrola[3,6], Viviane Scheibstock[5], Alfred Pohl[2,7], Carola-Bibiane Schönlieb[4], Wolfgang Birkfellner[1]**

[1] Center for Medical Physics and Biomedical Engineering, Medical University Vienna, Vienna, Austria

[2]Department of Medicine, Danube Private University (DPU), Krems, Austria

[3] ACMIT GmbH (Austrian Center for Medical Innovation and Technology), Wiener Neustadt, Austria

[4]Department of Applied Mathematics and Theoretical Physics, University of Cambridge, Cambridge, United Kingdom

[5]Clinical Institute for Diagnostic and Interventional Radiology and Nuclear Medicine, University Hospital Wiener Neustadt, Wiener Neustadt, Austria

[6]The BioRobotics Institute, Sant’Anna School of Advanced Studies, Pisa, Italy

[7]Clinical Department of Ophthalmology and Optometry, University Hospital Wiener Neustadt – NOE LGA, Corvinusring 3-5, 2700 Wiener Neustadt, Austria

*** Corresponding author (sepideh.hatamikia@meduniwien.ac.at)**

## Abstract

Medical image reconstruction is the process of transforming raw measurement data into clinically interpretable volumetric images and directly affects the quality of the resulting image. Artificial intelligence-based tomographic reconstruction extends this process by utilizing data driven models that better handle noise, sparse view acquisition, and low dose settings. However, these methods are data hungry and require large datasets to be trained effectively. This dataset provides a rich collection of 1,045 pairs of low- and high-dose cone-beam computed tomography (CBCT) projections acquired using a novel phantom with a wide range of variation capabilities, along with their corresponding reconstructed images. Its primary research application is to train learnable tomographic reconstruction methods so that a model can take low dose projection data as input and reconstruct an image with the quality of a high dose acquisition. Hence, the model leverages the benefits of low dose exposure while still achieving the high image quality of with high dose scans. This is the first CBCT dataset providing paired low- and high-dose raw projections and corresponding reconstructions making it a valuable benchmark resource for advancing AI-driven low-dose CBCT reconstruction research and clinically deployable reconstruction algorithms.

## Background & Summary

Cone-beam computed tomography (CBCT), a dedicated variant of CT, uses a cone-shaped X-ray beam and flat-panel detector to acquire volumetric images in a single rotational scan. Compared with conventional CT, CBCT offers the advantages of on-site image acquisition, compact system design, and generally lower radiation exposure. Owing to these advantages, CBCT has become widely used in dentistry, orthopedics, angiography, and image-guided surgery and radiotherapy [1-4].

Image reconstruction converts raw projection data into clinically interpretable volumetric images and is a major determinant of image quality. Conventional CBCT reconstruction methods are broadly classified as analytical or iterative. Analytical approaches, particularly the Feldkamp–Davis–Kress (FDK) algorithm, remain the clinical standard because of their computational efficiency and simplicity [5]. However, they assume ideal acquisition conditions and are highly susceptible to noise and artifacts when projection data are incomplete or acquired under non-ideal geometries [6]. Iterative reconstruction (IR) methods address these limitations by incorporating physical imaging models and regularization within an optimization framework, producing improved noise suppression and image quality [7].

A major challenge in CBCT is reducing radiation dose while maintaining diagnostic image quality. Guided by the ALARA (As Low As Reasonably Achievable) principle [8], reducing tube current, tube voltage, or the number of projections lowers patient radiation exposure but also increases quantum noise, photon starvation, and streak artifacts, degrading image quality. This trade-off is particularly more important in pediatric imaging and for patients requiring repeated scans, where cumulative radiation exposure is a significant concern. Conventional reconstruction algorithms, especially FDK, often fail under these low-dose conditions, and IR methods improves this but at the cost of substantially higher computational complexity motivating the development of more advanced reconstruction methods [9].

Artificial intelligence (AI), particularly deep learning, has emerged as a promising solution to this challenge. By learning the mapping between degraded low-dose measurements and high-quality images, AI-based reconstruction methods overcome many limitations of analytical and traditional iterative approaches, enabling improved noise suppression, better structural preservation, and faster reconstruction than conventional IR methods. Emerging research employing architectures such as convolutional neural networks (CNNs), generative adversarial networks (GANs), and transformers have demonstrated improved noise suppression, structural preservation, and faster reconstruction compared with IR methods [10–14].

However, these models are inherently data-intensive and require large, diverse datasets. The limited availability of research community to get access to such suitable datasets has become a major barrier to the development and validation of efficient AI-based CBCT reconstruction methods [15].

To address this gap, this study presents a CBCT dataset comprising 1,045 paired low- and high-dose acquisitions of a novel phantom spanning a broad range of radiodensities and anatomical variations. The dataset includes paired raw projection data and corresponding reconstructed volumes, enabling supervised training of AI-based reconstruction methods that recover high-dose image quality from low-dose acquisitions. This is the first publicly available CBCT dataset providing paired low- and high-dose projection data together with their corresponding reconstructions. As such, it provides a valuable benchmark for developing and evaluating AI-driven low-dose CBCT reconstruction algorithms, supporting research in dose reduction, noise suppression, sparse-view reconstruction, and clinically deployable deep learning methods. Figure 1 illustrates the dataset concept and a baseline framework demonstrating a potential use of the proposed CBCT dataset.

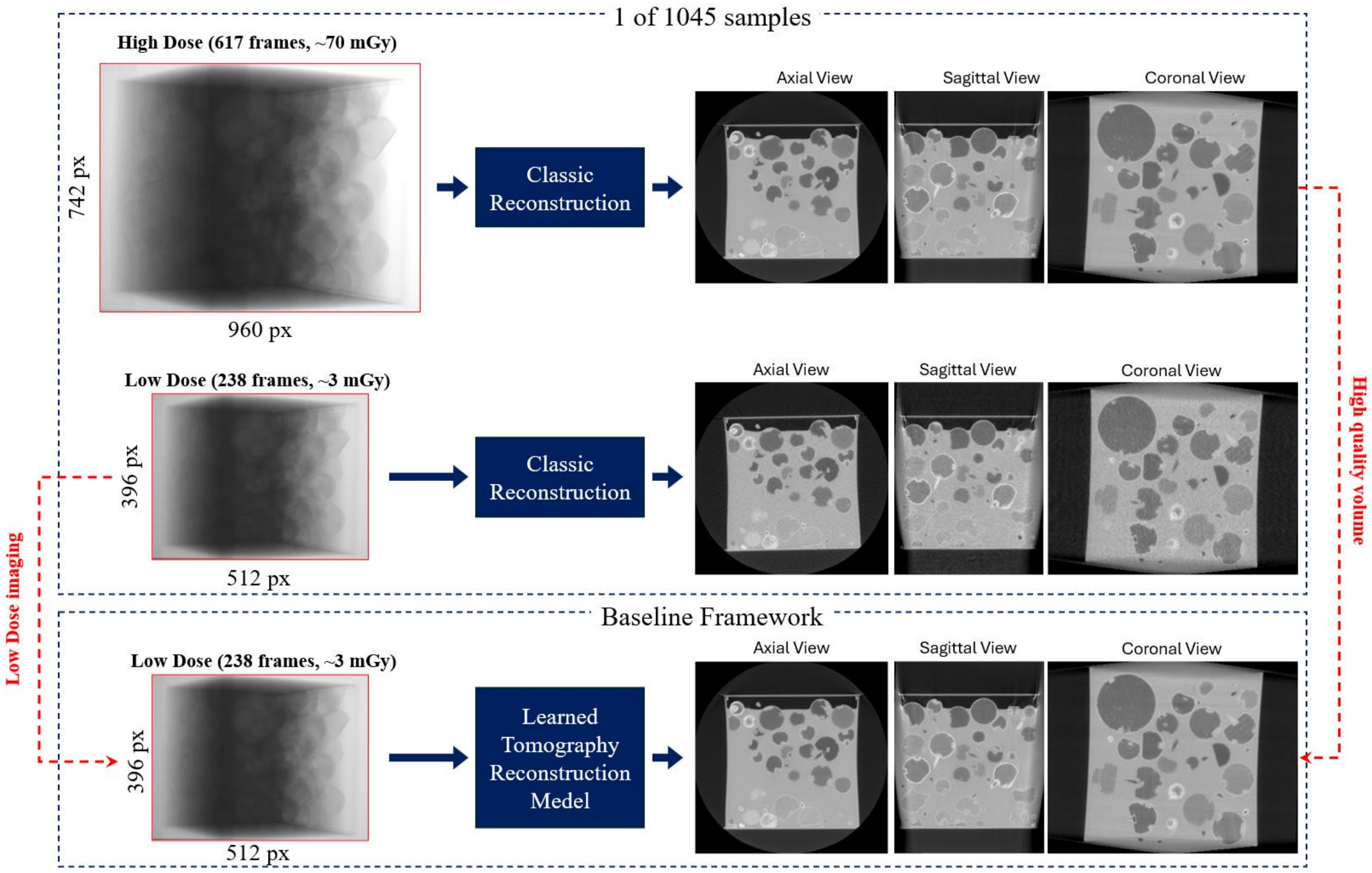

**Figure 1.** Dataset concept and a baseline potential framework for HiLo-CBCT-LTR dataset.

# Methods

## ChaosCube Phantom Design

The CBCT dataset was acquired using an in-house developed stochastic reconfigurable phantom, referred to as the “ChaosCube”. The phantom is a 17 × 17 × 17 cm cube designed to generate structural variability while reproducing a broad range of clinically relevant radiodensities. It contains various components with diverse geometries (flattened spheres of five different diameters: 15 mm, 25 mm, 35 mm, 50 mm, and 70 mm, connected by cylindrical rods of three different lengths of 25 mm, 32.5 mm with 6 mm diameter and cylinders shape models were 1cm per infill, 7 infill in one cylinder with 20mm diameter). These components were fabricated using Prusa i3 MK3S printer using five different 3D-printing materials including PETG (Prusamente PETG, Prusa Research a.s., Prague, CZ), ASA (RS PRO ASA, RS Group, London, UK), Biofusion (Extrudr Biofusion, FD3D GmbH, Lustenau, AT), Stonefil PLA (StoneFil PLA Filament - Conrete, FormFutura B.V., Amsterdam, NL), and Magnetic Iron PLA (Proto-Pasta Magnetic Iron Composite PLA Filament, Protoplant, INC, Vancouver, WA, USA).

These 5 materials have very different starting properties (HU), which are then further tuned by changing the infill density during printing. 18 different material infill densities ranging from 47% to 100% (47%, 50%, 53%, 57%, ..., 100%). In addition, anatomically inspired tumor phantoms, developed in our previous work [17], were incorporated to provide realistic soft-tissue structures (Figure 2). A chain of metal screws was also included to simulate the presence of metallic implants.

The combination of geometries, materials, and printing parameters enabled the phantom to produce reconstructed attenuation values across a wide Hounsfield Unit (HU) range. This included approximately −500 to 380 HU, representing lung and soft tissues, 1100 to 3000 HU, corresponding to cortical bone-like structures, and values exceeding 3000 HU to emulate metallic implants. Consequently, the ChaosCube phantom reproduces the extensive radiodensity spectrum encountered in clinical CBCT imaging while incorporating realistic tumor-mimicking anatomy [16, 17] and metal implant scenarios.

Figure 2 illustrates the phantom materials and components with different shapes, sizes, and colors, which can efficiently represent different body parts in CBCT images.

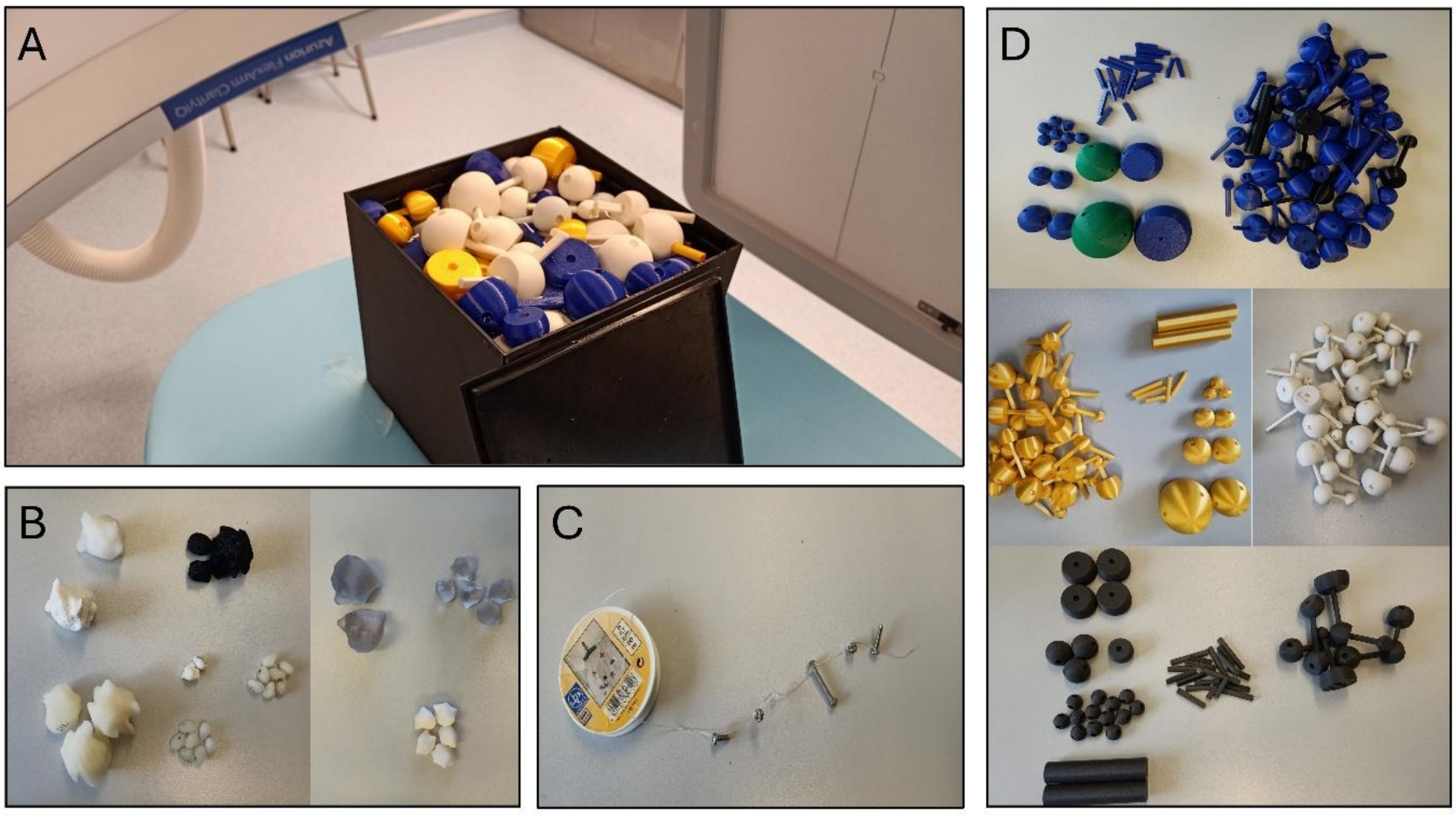

**Figure 2.** (A) All phantom filled in water inside a box container, (B) Realistic tumor phantoms (C) Screw chain, and (D) Phantom components with different shape, size, and materials.

## Experimental Procedure

To maximize variability and enable paired low- and high-dose analysis, a rigorous acquisition protocol was implemented.

- **Phantom reconfiguration:** Prior to each scan, the internal components of the ChaosCube were manually mixed within the phantom container (made of standard PLA (Polylactic Acid)) to generate a new random arrangement of shapes, materials, orientations, and spatial positions.

- **Water immersion:** The phantom was filled with water to provide a consistent background attenuation corresponding to a baseline Hounsfield Unit (HU). A custom locking lid secured the internal components, preventing movement and ensuring complete submersion throughout the scan.

- **Metal artifact simulation:** For a selected set of acquisitions, a chain of screws suspended with monofilament fishing line was added to simulate high-density metallic implants and evaluate metal-induced artifacts.

- **Dataset acquisition:** Data were collected over 14 scanning sessions (see Section CBCT dataset acquisition). For each session, a different combination of phantom components and printing materials was randomly selected and placed inside the ChaosCube. The contents were then reshuffled using chopsticks before every acquisition to create a unique internal configuration with varying geometries, orientations, and positions. Each configuration was subsequently imaged using both low- and high-dose protocols, producing paired datasets with a one-to-one correspondence between dose levels (see Section ‘CBCT Dataset Acquisition’).

## CBCT Dataset Acquisition

CBCT data were acquired using a Philips Azurion C-arm imaging system operating with a circular scan trajectory. The imaging geometry consisted of a source-to-detector distance of 119.49 cm and a source-to-isocenter distance of 81 cm, resulting in a cylindrical field of view (FOV) with an approximate diameter of 24 cm along the $z$-axis.

To generate paired datasets for supervised learning and quantitative comparison, two acquisition protocols with different radiation dose levels were employed:

- **High-quality (high-dose) Protocol:** Utilizing the “Head” setting (*CBCT HQ 30 B/s – 21s*), this mode acquired 617 usable projections over a 21-second duration, delivering a radiation dose of approximately 70 mGy.

- **Low-quality (low-dose) Protocol:** Utilizing the “Thorax” protocol’s “Prop 4s” setting, this mode acquired 238 projections over a 4-second duration, significantly reducing the radiation exposure to approximately 3 mGy.

Using these two protocols, a total of 1045 paired low- and high-dose CBCT acquisitions were collected (total 2090 volumes). The complete imaging parameters are summarized in Table 1, while Figure 3 illustrates the Philips Azurion CBCT system (Figure 3) together with representative reconstructed volumes obtained from different phantom configurations (Figure 4).

**Table 1.** Image acquisition parameters used for measurements of this study.

| Parameter | High-quality (high-dose) Protocol (Head) | Low-quality (low-dose) Protocol (Thorax) |
| --- | --- | --- |
| **Scanning Time** | 21 Seconds | 4 Seconds |
| **Radiation Dose** | ~ 70 mGy | ~ 3 mGy |
| **Terminal Voltage (kVp)** | 120 kV | 120 kV |
| **Tube Current (mA)** | ~ 425 mA (Derived from DICOM data) | 50 mA |
| **Exposure Time (per pulse)** | 12.5 ms (Average) | 3 ms |
| **Total Number of Projections** | 617 Frames | 238 Frames |
| **Projection Size (Col x Row)** | 960 × 742 | 512 × 396 |
| **Pitch** | ~ 0.39 mm | ~ 0.5 mm |

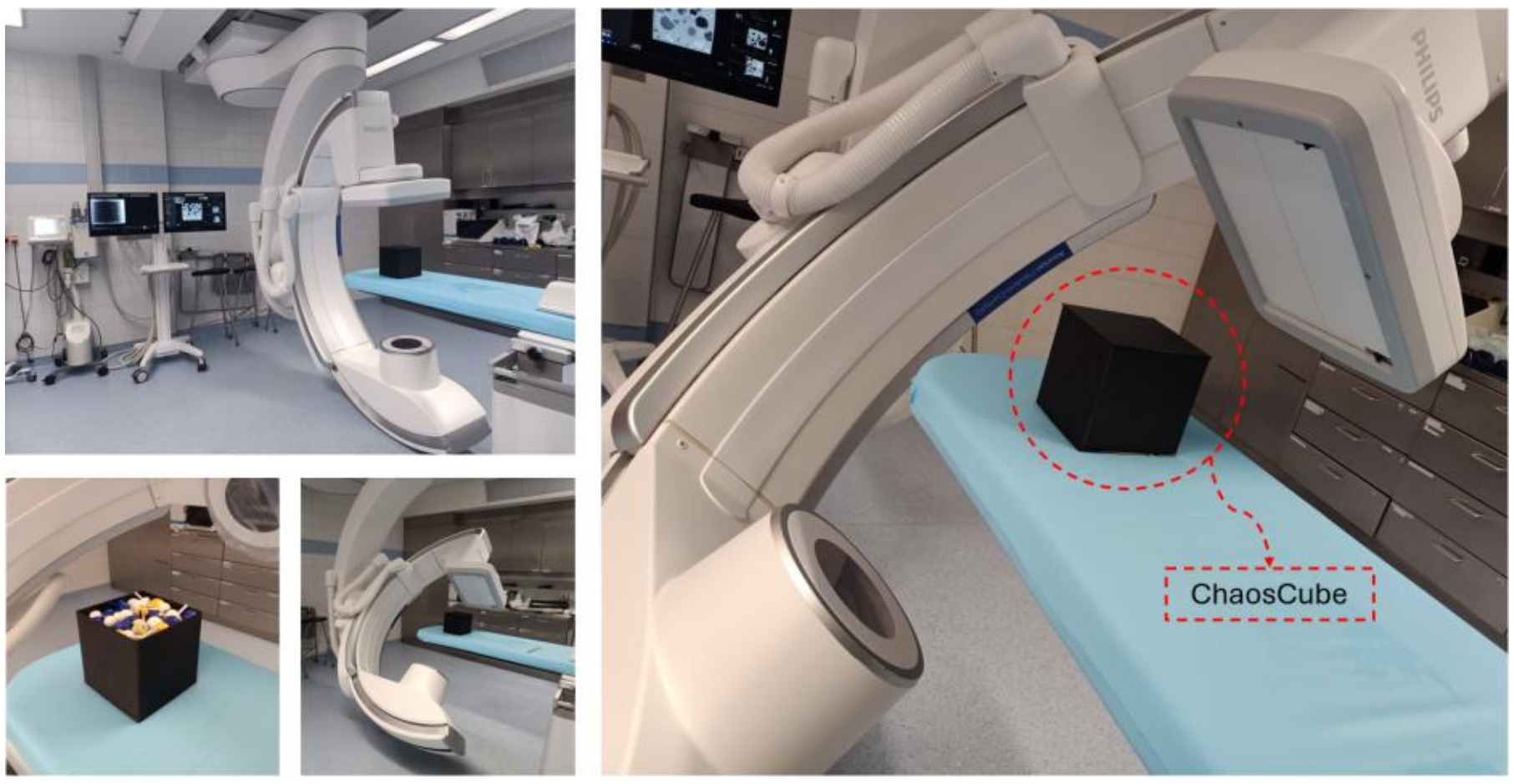

**Figure 3.** Philips Azurion C-arm CBCT system used for acquisition of imaging dataset installed at Clinical Institute for Diagnostic and Interventional Radiology and Nuclear Medicine, University Hospital Wiener Neustadt, Wiener Neustadt, Austria.

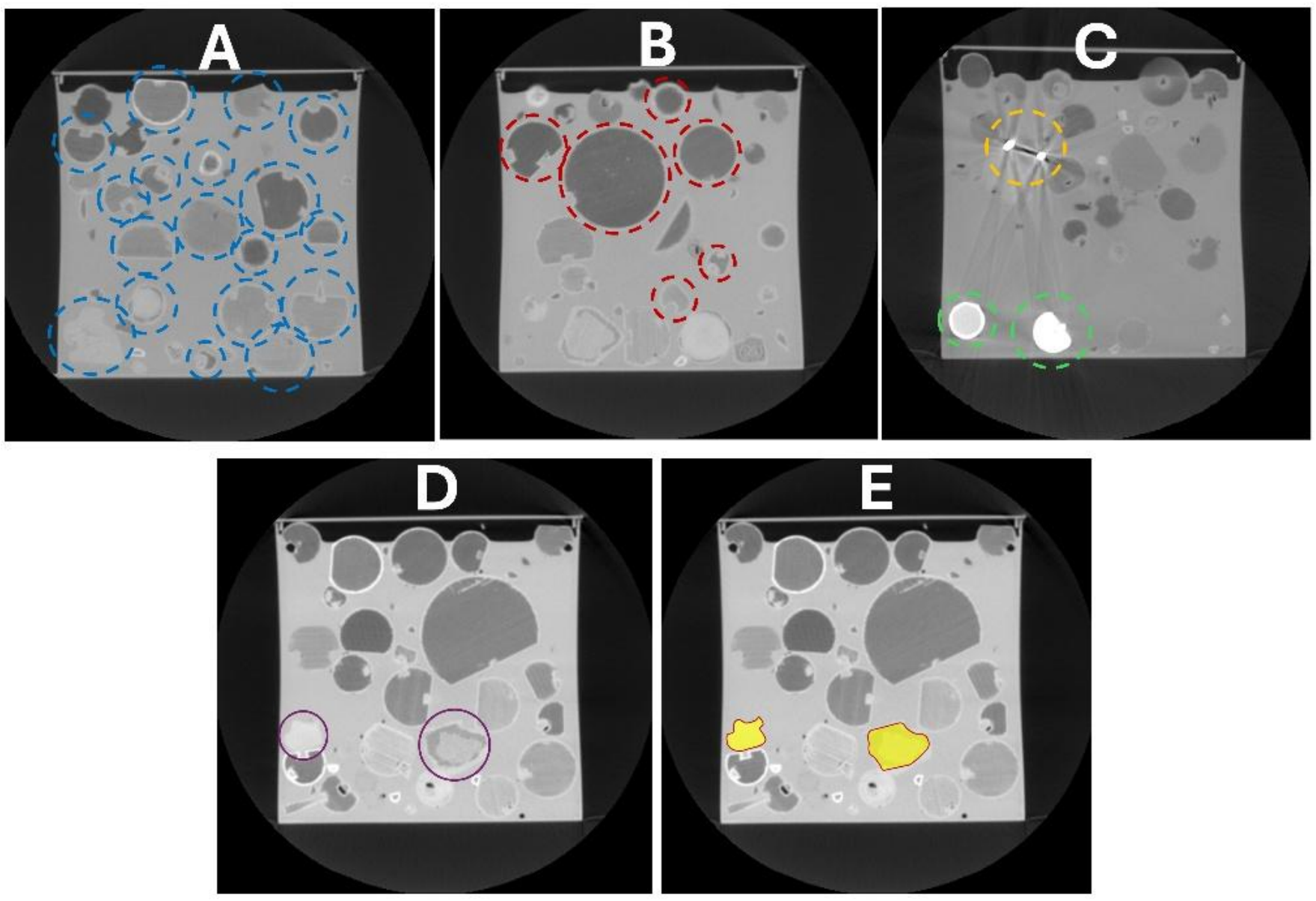

**Figure 4.** Example of some volume slices showing (A) the large variation in object infill patterns and material densities (Blue circles), (B) a wide range of object sizes and shapes (red circles), (C) an example containing a metal implant (yellow circle) and bone-like structures (green circles) and (D) example with containing fabricated tumor-like objects (purple circles) and (E) corresponding segmentations (Yellow segmentations).

## Image Processing and Analysis

For data curation from CBCT system, raw DICOM data, including both projection-space frames and reconstructed volumes, were exported directly from the scanner. To preserve data integrity, the PACS (Picture Archiving and Communication System) was bypassed to avoid automated post-processing or compression. Following acquisition of all data pairs, the projection data were reconstructed using the proprietary Philips Azurion processing engine. The spatial parameters for the reconstructed volumes remained consistent across both protocols to ensure voxel-wise comparability. Table 2 represents the reconstructed volumes specifications in both imaging protocols.

**Table 2.** Reconstructed Image Parameters.

| Parameter | High-Quality 3D | Low-Dose 3D |
| --- | --- | --- |
| **Total Slices** | 384 | 384 |
| **Slice Dimension (Col x Row)** | 384 × 296 | 384 × 296 |
| **Pitch** | ~ 0.6 mm | ~ 0.6 mm |

## Data Records

The resulting dataset was categorized into four primary repositories. 1) High-dose projections, 2) Low-dose projections, 3) High-dose reconstructed volumes, 4) Low-dose reconstructed volumes. The dataset consists of 617 and 238 projections for high dose and low dose protocols, respectively, and 384 slices related to reconstructed volumes per protocol (1045 high dose volumes and 1045 low dose volumes). The raw DICOM files were converted to Nearly Raw Raster Data (NRRD) format, and all device-specific and other non-essential metadata were removed. Only the essential information required to load and retrieve the data was retained. The repository is organized into two main folders: Projection2D and Volume, containing the 2D sinograms and volumetric data, respectively. Each folder contains two subfolders, HIGH and LOW, corresponding to the high- and low-dose cases. The files are sequentially numbered from 0001 to 1045 and follow the naming conventions shown below:

- **2D projections:** Projection_2D_[HIGH/LOW]_XXXX.nrrd
- **Volumes:** VolumeData_[HIGH/LOW]_XXXX.nrrd

where XXXX represents the four-digit sequential file number.

The full data is publicly available on Hugging Face [20] website with detailed documentation describing the dataset structure, file organization, and recommended usage. All CBCT images are provided in NRRD format, allowing straightforward visualization and analysis using widely available open-source medical imaging software. The sinogram files also contain a custom header field, projection angles, which is required for accurate reconstruction.

## Technical Validation

Philips Azurion CBCT system used undergo regular maintenance and calibration, ensuring optimal performance. At University Hospital Wiener Neustadt, at Clinical Institute for Diagnostic and Interventional Radiology and Nuclear Medicine where data collection took place, quality assurance is routinely conducted as part of standard patient care. The CBCT acquisition protocols were supported by experienced clinicians and technicians who routinely work with these scanners in clinical settings.

As the dataset's CBCT volumes were reconstructed using the proprietary Philips processing engine, applying alternative research-based reconstruction pipelines can introduce slight rotational shifts between low-dose and high-dose pairs across certain scanning formations. However, this orientation error can straightforwardly resolved by applying a PyTorch-based Spatial Transformer Network (STN) registration to match the provided Philips-reconstructed dataset [18-19].

## Usage Notes

The dataset will be available in the Hugging Face [20] repository along with a brief description of its usage. All CBCT Projections and images are provided in NRRD format and can be visually inspected using various open-source medical image viewers, such as 3D Slicer[1] and ITK-SNAP[2].

[1] https://slicer.org/
[2] https://www.itksnap.org/

To facilitate usability, we provide a demo code to perform reconstruction of the projection data using the open access Tomographic Iterative GPU-based Reconstruction (TIGRE) toolbox [21] (see Code availability section for details). All corresponding code is included in the same data repository to ensure full reproducibility and to support transparent, standardized reuse of the dataset.

The development of this CBCT dataset represents an important contribution to the research community by providing an open-access resource to support advances in AI-driven low-dose CBCT reconstruction and medical imaging research. The primary aim of the dataset is to facilitate the development and training of learnable tomographic reconstruction models capable of generating high-quality images from low-dose projection data using open-source data and learned tomographic reconstruction algorithms. This approach has the potential to substantially reduce radiation exposure while maintaining diagnostic image quality. To the best of our knowledge, the only other publicly available CBCT dataset providing projection data is the Cone-Beam CT Reconstruction for Radiation Therapy (COBRA) dataset [22]. Although COBRA includes real patient CBCT data, it does not provide paired high-dose and low-dose projection data together with their corresponding reconstructed volumes. Therefore, our dataset represents, to the best of our knowledge, the first open-access CBCT dataset providing paired high-dose and low-dose projection data and corresponding reconstructed volumes, offering a unique resource for the development and evaluation of AI-based low-dose reconstruction methods. Additionally, by enabling direct learning between low-dose inputs and high-quality reconstruction targets, the dataset supports research not only on dose reduction but also research on noise suppression, sparse-view reconstruction, and generalizable deep learning frameworks for relevant CBCT applications.

## Data availability

The ChaosCube dataset generated and analyzed during the current study is publicly available in the Hugging Face repository at https://huggingface.co/datasets/Sepideh-Hatamikia/HiLo-CBCT-LTR.

## Code availability

The code for this study is available in the same data repository (https://huggingface.co/datasets/Sepideh-Hatamikia/HiLo-CBCT-LTR), under the Code directory. It includes scripts for loading and interpreting the data and headers, as well as implementing the reconstruction algorithm on individual instance or all projections in a folder.

# Acknowledgment

Part of this study was supported by NÖ FTI Grundlagenforschung project (Project number: GLF21-1-001) and COMET Module SD-OpT (FFG project number FO999888360) operated by the Austrian Center for Medical Innovation and Technology (ACMIT).